\pdfoutput=1
\documentclass[sigconf, nonacm, pbalance]{acmart}

\hypersetup{hidelinks}

\usepackage{float}
\usepackage{multirow}
\usepackage{tabularx}
\usepackage{algorithm}
\usepackage{algorithmic}

\newcommand{\dn}[1]{{\scriptsize($-$#1)}}

\begin{document}

\title{Text-to-SQL Parsing via Internalized CoT}

\author{Tianyu Cheng}
\affiliation{%
  \department{School of Computer Science}
  \institution{Northwestern Polytechnical University}
  \city{Xi'an}
  \country{China}
}
\email{ctyu@mail.nwpu.edu.cn}

\author{Qun Chen}
\affiliation{%
  \department{School of Computer Science}
  \institution{Northwestern Polytechnical University}
  \city{Xi'an}
  \country{China}
}
\email{chenbenben@nwpu.edu.cn}

\begin{abstract}

Chain-of-Thought (CoT) prompting has significantly advanced Text2SQL parsing by eliciting step-by-step reasoning. However, typical approaches for Text2SQL model the parsing process as a strictly linear text sequence, which is unfortunately not well aligned with the relational, non-linear nature of database schema. Such misalignment may lead to severe error propagation, where an initial mistake compromises subsequent SQL generation. Meanwhile, existing graph-based Text2SQL models essentially encode static database schema, remaining largely agnostic to ad-hoc reasoning process.
To enable ad-hoc structured parsing, this paper presents a novel approach of \textbf{i}nternalized \textbf{C}hain-\textbf{o}f-\textbf{T}hought for Text2SQL (iCoT-SQL). It first constructs a heterogeneous CoT graph that explicitly models parsing steps as active nodes alongside the natural language query and database schema. By defining structural edges that capture logical flow and schema linking, it implicitly reformulates the task from generating a linear reasoning sequence to structured routing within a CoT graph. iCoT-SQL leverages a routing-driven attention mechanism in the phase of model training to dynamically supervise structured parsing process. To empirically validate the efficacy of iCoT-SQL, we have implemented it based on the encoder-decoder architecture of T5 model. {Our extensive experiments on Spider, its two robustness variants, and BIRD show that iCoT-SQL achieves consistent performance gains over the existing linear and graph-based alternatives, with the biggest gains concentrated on Hard and Extra-Hard queries. Furthermore, the rigorous controlled experiments, in which we compare iCoT-SQL against the same backbone receiving the same rationale as plain text, confirm the benefit of internalizing CoT.}

\end{abstract}


\maketitle

\section{Introduction}

{Text2SQL concerns natural-language access to the relational data behind web applications and services, which web users and LLM-based web agents increasingly query in natural language; it addresses the core semantic challenge of grounding such questions in large database schemas.} In recent years, Large Language Models (LLMs) \cite{zhao2023survey, dong2024survey} have significantly advanced semantic parsing of Text2SQL \cite{hong2025next, 10.1145/3737873}. By leveraging in-context learning \cite{dong2024survey, pourreza2023din} and Chain-of-Thought (CoT) prompting \cite{wei2022chain, wang2022self}, modern LLMs can decompose complex user queries into step-by-step logical deductions, achieving remarkable success on real scenarios. Recent surveys\cite{10.1145/3737873,su2026agentic} highlight a research shift in Text-to-SQL, evolving from monolithic zero-shot prompting to sophisticated agentic and Retrieval-Augmented Generation (RAG) pipelines. 

However, as the field progresses towards massive databases containing thousands of intertwined tables and columns (such as the BIRD benchmark \cite{li2023can}), the prevailing CoT approach exhibits an inherent architectural limitation: it reduces multidimensional relational logic into a strictly one-dimensional linear text sequence. This linear formulation intrinsically leads to a phenomenon we term the \textit{Dimension Mismatch}. Formally, we use the term to denote the structural gap between one-dimensional, left-to-right autoregressive reasoning and the two-dimensional, constraint-rich topology of relational schema. Databases are governed by relational algebra; they are highly non-linear, topological graphs connected by intricate primary and foreign key constraints \cite{wang2020rat, bogin2019representing}. However, LLMs generate reasoning steps via auto-regressive, token-by-token sequence \cite{touvron2023llama}. When a linear reasoning chain attempts to traverse a complex non-linear schema, it may operate blindly and lose capability of self-correction. Consider the following typical scenario in Text2SQL: if an LLM selects an incorrect starting table or misinterprets an ambiguous column name early in its CoT, the auto-regressive mechanism would rigidly commit to this error. The model is then driven into an unrecoverable generation state, triggering a hallucination cascade where errors propagate across subsequent SQL clauses. 

\begin{figure*}[htbp]
    \centering
    \includegraphics[width=0.92\textwidth]{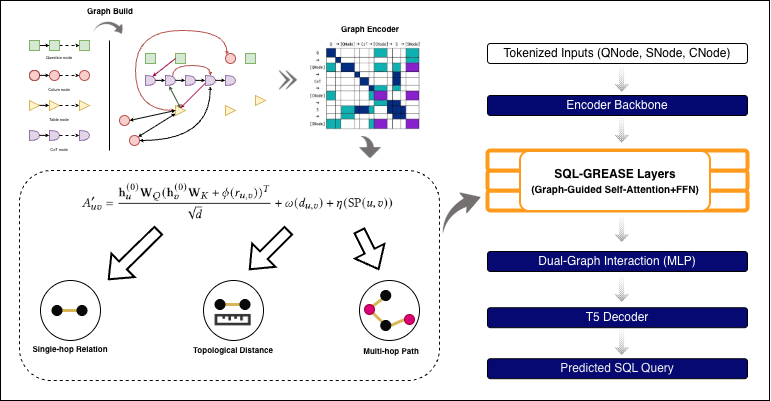}
    \caption{\textbf{Overall framework of the proposed iCoT-SQL} \textit{Left:} The heterogeneous CoT graph explicitly links Question nodes (green), Column nodes (red), Table nodes (yellow), and CoT nodes (purple) into a unified structured map. \textit{Center \& Right:} The topological structure of CoT graph is encoded into relation matrices and injected directly into a dual-graph encoder. The self-attention mechanism modulates the sequence modeling by applying explicit penalty biases for various topological information, including single-hop relations, topological distances, and multi-hop paths, effectively mitigating topological drift before decoding. {The graph-guided encoder--decoder follows GRL-SQL~\cite{gong2024graph}; iCoT-SQL adds the CoT nodes (purple) and the edges that connect them to the question, the schema and each other.}}
    \Description{Overview of iCoT-SQL: question, schema, and reasoning nodes form a heterogeneous graph. Relation, distance, and path biases are injected into a T5 encoder-decoder to guide SQL generation.}
    \label{fig1}
\end{figure*}

To mitigate hallucination cascades, recent efforts have explored multi-agent frameworks and iterative self-correction loops \cite{pourreza2023din,wang2023mac,talaei2024chess,zhang2025understanding,yang2025confidence}. However, while these token-intensive methods can patch surface-level syntactic errors, they still struggle to resolve the underlying dimension mismatch. Stacking additional linear text to reflect on broken linear CoT usually cannot provide the true geometric grounding required for complex database traversal. On the other hand, existing graph-based Text2SQL approaches have managed to improve semantic parsing by mapping database metadata into structural biases. For instance, RASAT \cite{qi2022rasat} integrates relational structures into a pre-trained T5 encoder through relation-aware attention biases.
Similarly, the models like GRL-SQL \citep{gong2024graph} and SADGA \citep{cai2021sadga} achieve robust topological encodings by explicitly mapping tabular metadata, such as primary and foreign keys, into discrete structural biases within the language model's encoder. To alleviate the rigidity of static schema linking, some proposals like ISESL-SQL \citep{liu2022semantic} dynamically optimize edge weights within the Question-Schema space during training. 

{
We observe that a critical limitation of the existing graph-based approaches, including those featuring training-time model adjustments, is that they only provide a map for SQL parsing, but leave the crucial task of routing in the map, or the multi-step reasoning required to deduce SQL, to an unmodeled black box hidden within a decoder. They can effectively encode the skeleton of a database, but without instantiating CoT steps, they still struggle to address the challenge of dimension mismatch.}   
To fill this void, this paper presents iCoT-SQL, the first approach of internalizing CoT, which explicitly model CoT reasoning steps as active node anchors in a graph map and then leverages them to enable ad-hoc structured routing for Text2SQL deduction. Rather than merely modeling schema metadata, iCoT-SQL constructs a \textit{CoT Topology}, directly fusing the reasoning process into structural encoding.  Our proposition is that logical deduction in Text2SQL should not be modeled as generating a linear story, but rather as executing ad-hoc routing over a structured map. As sketched in Figure~\ref{fig1}, the proposed iCoT-SQL integrates natural language query, database schema and logical deduction sequences into a heterogeneous but cohesive graph map, in which parsing steps are explicitly modeled as path anchors. With the structured map, iCoT-SQL effectively reformulates Text2SQL parsing as a task of graph routing. 

{
To evaluate the efficacy of the proposed approach, we have implemented an internalized CoT engine based on the encoder-decoder architecture (instantiated via the T5 model). It directly injects required routing information into a self-attention mechanism, which serves as an ad-hoc structured routing learner. In the mechanism, structural biases are designed to be trainable parameters learned end-to-end from the SQL objective. As a result, instead of relying on hand-crafted fixed offsets, the model can learn to up-weight the relation types and paths that help predict the SQL and down-weight the others.
Specifically, we have implemented the iCoT-SQL on top of GRL-SQL \citep{gong2024graph}, which is unfortunately not open-sourced. iCoT-SQL extends the original question--schema graph of GRL-SQL in a critical way: it adds CoT nodes, one per reasoning step of a rationale, and models the edges that connect each reasoning step to question words, schema items and its next step. Rather than merely modeling schema metadata as GRL-SQL does, iCoT-SQL thus turns its schema graph into a \textit{CoT Topology} that fuses the reasoning process into structural encoding.
}

It is noteworthy that to facilitate structured routing, the encoder-decoder architecture provides two advantages over the decoder-only ones: 1)  a bidirectional encoder is uniquely capable of globally assimilating the non-linear, heterogeneous graph relationships without the constraints of causal masking. This unmasked attention space allows graph routing engine to compute various helpful topological information simultaneously; 2) its autoregressive decoder is entirely decoupled from the spatial graph routing process, allowing it to focus exclusively on synthesizing formal, rule-based SQL syntax conditioned on the encoded structural map. This elegant decoupling naturally reconciles the dimension mismatch between relational database topologies and sequential token generation while retaining inference efficiency. 

In summary, our primary contributions are as follows:
\begin{itemize}
    \item We present iCoT-SQL, which is the first approach of internalized CoT for Text2SQL parsing. Conceptualizing parsing steps as active node anchors on a structural map, it can effectively alleviate the challenge of dimension mismatch. 
    
    \item We design and implement an internalized CoT engine based on an encoder-decoder architecture (instantiated via T5 model). The engine fulfills ad-hoc routing through a self-attention mechanism, which integrates various reasoning anchors into the encoder. {Built on top on GRL-SQL, the iCoT-SQL engine extends the graph-guided T5 encoder--decoder of GRL-SQL, and computes its relation, distance and path biases over the extended CoT graph, so that attention can follow routes that pass through reasoning steps.} 
    
    \item {We validate the efficacy of iCoT-SQL by an extensive empirical study on Spider, Spider-Syn, Spider-Realistic and BIRD. Our experimental results show that iCoT-SQL achieves consistent performance gains over the existing linear and graph-based alternatives, with the biggest gains concentrated on Hard and Extra-Hard queries. Furthermore, the rigorous controlled experiments, in which we compare iCoT-SQL against the same backbone receiving the same rationale as plain text, confirm the benefit of internalizing CoT.}

\end{itemize}

\section{Related Work}

The advent of Large Language Models (LLMs) has fundamentally reshaped Text-to-SQL parsing. Early methods heavily relied on In-Context Learning (ICL) and Few-shot prompting, querying models to synthesize SQL based on retrieved domain examples \cite{rajkumar2022evaluating, gao2024text}. However, as the field advanced to handling massive databases  these methods hit a strict ceiling. Finding structurally relevant few-shot examples in a schema with thousands of columns became a bottleneck, leading the community to pivot towards step-by-step reasoning paradigms spearheaded by Chain-of-Thought (CoT) \cite{wei2022chain}. 

To tackle complex domain knowledge, recent state-of-the-art frameworks execute multi-turn and agentic workflows. Methodologies such as DIN-SQL \cite{pourreza2023din} and CHESS \cite{talaei2024chess} decompose the generation process into modular sub-tasks (e.g., schema linking, SQL generation, and self-correction). Furthermore, MAC-SQL \cite{wang2023mac} introduces multi-agent collaboration to interpret database states. Concurrently, the community has invested in specialized coding models like Code Llama \cite{roziere2023code} and DeepSeek-Coder \cite{guo2024deepseek}. While these linear-reasoning LLMs exhibit strong generalization, they are still prone to topological hallucinations due to the challenge of dimension mismatch. Stacking additional linear text (via Agentic reflection) to fix a broken initial linear sequence may result in infinite correction loops \cite{katsogiannis2023survey}. They also lack the intrinsic spatial geometry to backtrack logically.

Recognizing the limitations of linear CoT, the broader NLP community has witnessed the emergence of Tree-of-Thoughts (ToT) \cite{yao2023tree} and Graph-of-Thoughts (GoT) \cite{besta2024graph}. These frameworks model reasoning as a non-linear search process. However, applying them directly to Text-to-SQL is computationally intractable, as they rely on the LLM's inherently flawed internal capability to self-evaluate complex JOIN conditions \cite{wang2023mac}. The proposed iCoT-SQL framework instead offloads the evaluation to a unified reasoning map, where invalid thoughts are natively penalized by structural biases.

On the other hand, to mitigate the structural blindness of standard sequence-to-sequence models, researchers have extensively explored graph-based representations for Text-to-SQL \cite{katsogiannis2023survey}. Landmark architectures like RAT-SQL \cite{wang2020rat} and SADGA \cite{cai2021sadga} introduced relation-aware self-attention and dual-graph aggregation to explicitly encode the relational constraints of database schemas. Similarly, RASAT \cite{qi2022rasat} integrates such relational structures into a pre-trained T5 encoder through relation-aware attention biases. Subsequent works like LGESQL \cite{cao2021lgesql} utilized line graphs to enhance non-local relations, while Graphix-T5 \cite{li2023graphix} and GRL-SQL \cite{gong2024graph} integrated GNNs with pre-trained language models, mapping tabular metadata (e.g., primary/foreign keys) into discrete structural biases for the encoder. RESDSQL \cite{li2023resdsql} took a complementary angle, decoupling schema linking from skeleton parsing to mitigate error propagation between the two stages. To alleviate the limitation of rigid, rule-based schema linking, ISESL-SQL \cite{liu2022semantic} introduced an iterative deep graph learning method to dynamically optimize the alignment weights between questions and schemas during training. Most recently, DCG-SQL \cite{lee2025dcg} leverages contextual schema link graphs to improve the retrieval of few-shot demonstrations.

\section{Methodology}

\subsection{Overview}

Let a natural language query be defined as a sequence of tokens $\mathcal{Q} = \{q_1, q_2, \dots, q_{|\mathcal{Q}|}\}$. A corresponding relational database schema is denoted as $\mathcal{S} = \langle \mathcal{T}, \mathcal{C} \rangle$, where $\mathcal{T}$ represents the set of tables and $\mathcal{C}$ represents the columns. For complex domain tasks, an additional external database evidence sequence $\mathcal{E}$ is also provided. 

In our setting, we introduce an explicit intermediate reasoning space $\mathcal{C}_{step} = \{c_1, c_2, \dots, c_m\}$, whose elements are the step-wise reasoning units of a Chain-of-Thought (CoT) rationale written by a rationale generator. We reformulate Text-to-SQL from traditional one-dimensional sequence generation into structural routing via a topology-augmented objective:
\begin{equation}
\begin{split}
    & P(\mathcal{Y}_{sql} | \mathcal{Q}, \mathcal{S}, \mathcal{E}, \mathcal{C}_{step}) \\
    &\quad = \prod_{t=1}^{|\mathcal{Y}_{sql}|} P(y_t | y_{<t}, \mathcal{G}_{topology}(\mathcal{Q}, \mathcal{S}, \mathcal{E}, \mathcal{C}_{step}))
\end{split}
\end{equation}
where $\mathcal{G}_{topology} = (\mathcal{V}, \mathcal{E}_{rel})$ represents our heterogeneous CoT graph. In the rest of this section, we describe the technical details of the three phases of iCoT-SQL: 1) Heterogeneous CoT Graph Construction; 2) Training: Structured Routing Supervision; 3) Inference: Ad-hoc Reasoning Routing.

\subsection{Heterogeneous CoT Graph Construction}

{Given a question $\mathcal{Q}$, a schema $\mathcal{S}$, optional evidence $\mathcal{E}$, and a rationale, we build a heterogeneous graph over the question, the schema items and reasoning steps, and project it onto the tokens of the serialized input so that the encoder can use it as attention bias. CoT graph construction is rule-based and has no trainable parameters. It proceeds in four steps, summarized in Algorithm~\ref{alg:graph}{ (Appendix~\ref{app:graph-details})}. 
Specifically, iCoT-SQL constructs its CoT graph by extending the question-schema graph of GRL-SQL \cite{gong2024graph}. It inherits all the components of GRL-SQL's graph, including the question and schema nodes together with the schema, lexical and value edges between them. The core extension is the addition of CoT nodes, one per reasoning step of a rationale, and the edges that connect a reasoning step to question words, schema items and its next step.
}

\begin{figure}[t]
\centering

\includegraphics[width=0.7\linewidth]{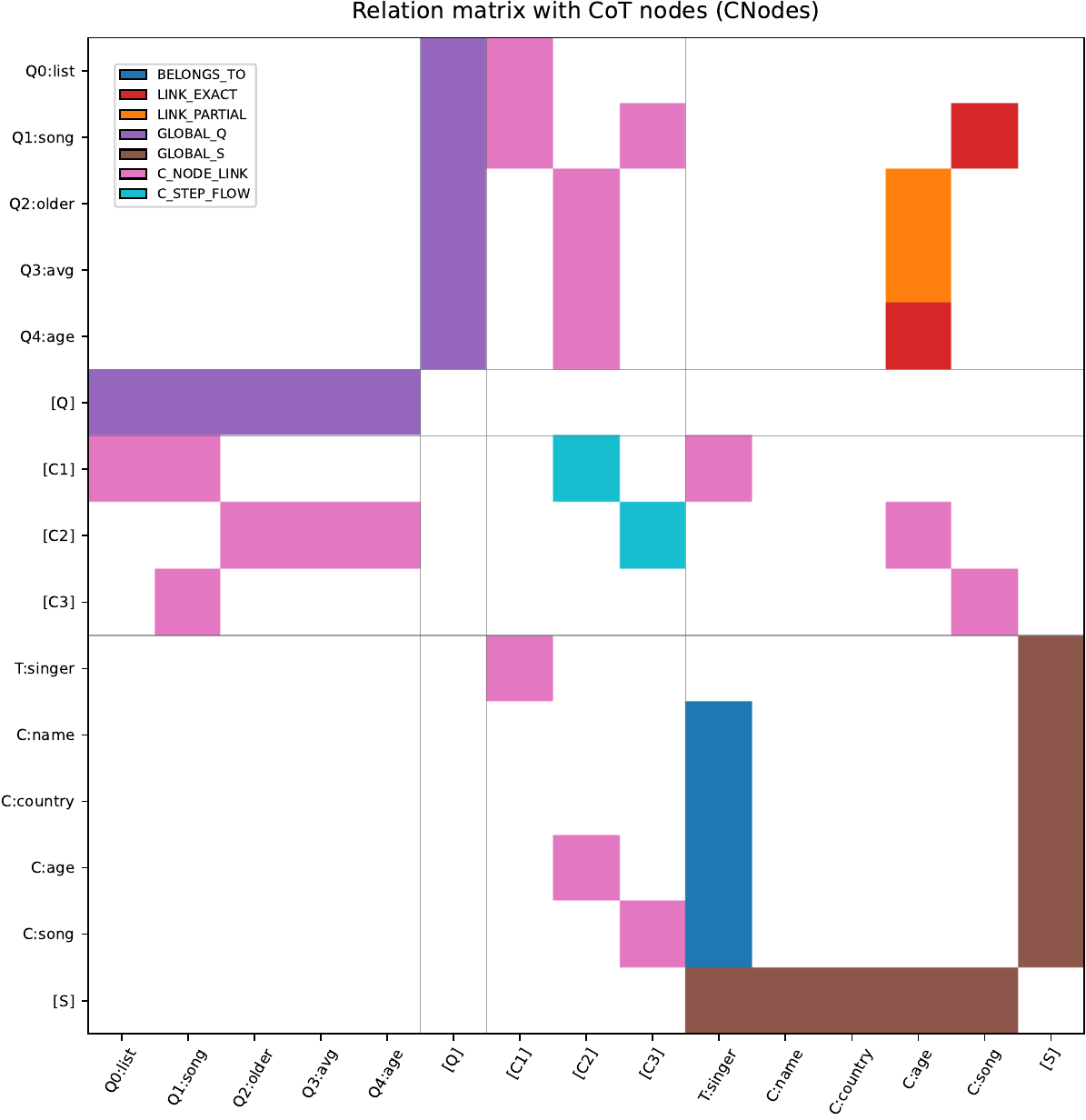}
\caption{Visualization of the token-level relation matrix $\mathcal{M}_{rel}$ for a real-world query in \textsc{iCoT-SQL}.}
\Description{A relation matrix grouped by question, reasoning-step, and schema nodes. Colored blocks indicate the typed links connecting these groups.}
\label{fig:matrix}
\end{figure}

Formally, the construction of CoT graph consists of the following steps:
\begin{enumerate}
    
\item 
{{
\textbf{Construction of Nodes:} the graph has four kinds of nodes. (i) \emph{Question nodes}: one per word of the question; for BIRD, the evidence $\mathcal{E}$ is appended to the question and treated as part of it;
(ii) \emph{Schema nodes}: one per table and one per column;
(iii) \emph{Reasoning nodes}: the rationale is split into steps $\mathcal{C}_{step}=\{c_1,\dots,c_m\}$ at line breaks and step enumerators (e.g., ``Step 1:'', ``1.''), or at sentence boundaries if the generator returns a single paragraph, and each step $c_i$ becomes one node $[C_i]$; (iv) \emph{Proxy nodes}: three virtual nodes, \texttt{[QNode]}, \texttt{[CNode]} and \texttt{[SNode]}, which aggregate the question, the rationale and the schema, respectively.} 

\item 
{
\textbf{Serialization:} the nodes are written into a single input sequence of $L$ tokens,} $\mathcal{Q} \rightarrow [\text{QNode}] \rightarrow \mathcal{C}_{step} \rightarrow [\text{CNode}] \rightarrow \mathcal{S} \rightarrow [\text{SNode}]$, in which each step is written as a special marker token $[C_i]$ followed by the text of $c_i$, and each schema item is written by its name. Through token-span alignment, we record the token positions $\mathrm{span}(u)$ that each node $u$ occupies: a question node covers the sub-word tokens of its word, a reasoning node covers its marker and the tokens of its step, a schema node covers the tokens of its name, and a proxy node covers its own special token.}

\item
\textbf{Construction of Edges:} {the CoT graph includes 5 types of edges (the full list shown in Table~\ref{tab:full-edge-schema}, Appendix~\ref{app:edge-schema}): (i) \emph{schema edges} inherited from table--column membership, primary keys and foreign keys; (ii) \emph{lexical links} between question nodes and schema nodes, by exact match of the normalized name (\texttt{REL\_LINK\_EXACT}) or by match of a sub-word of at least three characters (\texttt{REL\_LINK\_PARTIAL}); (iii) \emph{value links} (\texttt{REL\_LINK\_VALUE}) between a value mention, extracted by regular expressions, and a column containing it; (iv) \emph{reasoning edges}, which are specific to iCoT-SQL; and (v) \emph{global edges} between each proxy node and the nodes of its segment. }

Note that the edge types (i)--(iii) form the static question--schema graph of prior work \cite{qi2022rasat,gong2024graph}. iCoT-SQL simply inherits them unchanged from GRL-SQL. The critical extension is the (iv) type of reasoning edges, which model how reasoning steps relate to the question, the schema and each other. 
 The reasoning edges are built based on the text of each reasoning step. We apply the same exact, partial and value matching to $c_i$. Specifically, whenever $c_i$ mentions a table or column, we add a \texttt{REL\_COT\_LINK} edge between $[C_i]$ and that schema node. Similarly, we add a \texttt{REL\_COT\_LINK} edge between $[C_i]$ and every question node whose normalized word (stop words excluded) occurs in $c_i$. Consecutive reasoning steps are connected by directed \texttt{REL\_STEP\_FLOW} edges $[C_i]\rightarrow[C_{i+1}]$, which keep the order of the rationale. As a result, reasoning nodes encodes two types of paths that a static graph lacks: question $\rightarrow$ step $\rightarrow$ schema item (e.g., \textit{older} $\rightarrow [C_2] \rightarrow$ \texttt{C:age}), which grounds a question phrase through the step that interprets it, and schema item $\rightarrow$ step $\rightarrow$ schema item, between items that one step mentions together. Furthermore, \texttt{REL\_STEP\_FLOW} extends both across consecutive steps. {It is noteworthy that each new type of reasoning edge has a distinct role: \texttt{REL\_COT\_LINK} grounds a step in the question words it interprets and the schema items it uses, which supplies links that string matching cannot find; \texttt{REL\_STEP\_FLOW} records the order in which the steps are applied, which tells the parser how the grounded items are combined; and the global edges of \texttt{[CNode]} let the encoder aggregate the rationale as a whole, as \texttt{[QNode]} and \texttt{[SNode]} do for the question and the schema.}

\item
{Construction of Matrices:} {finally, we project the graph onto tokens and compute the three tensors used by the encoder: i) the relation matrix $\mathcal{M}_{rel}\in\mathbb{N}^{L\times L}$:  for tokens $i\in\mathrm{span}(u)$ and $j\in\mathrm{span}(v)$, it stores the type of the edge from $u$ to $v$ at $\mathcal{M}_{rel}[i,j]$, and a reserved \textsc{none} type (id 0) if there is no such edge; ii) the shortest-path distance matrix $\mathcal{M}_{dist}\in\mathbb{N}^{L\times L}$: treating the non-\textsc{none} entries of $\mathcal{M}_{rel}$ as undirected edges, it records a breadth-first search bounded at $K$ hops, in which pairs more than $K$ hops apart fall into a single unreachable bucket; iii) the path tensor $\mathcal{P}_{edge}\in\mathbb{N}^{L\times L\times K}$, whose entry $\mathrm{SP}(i,j)=\mathcal{P}_{edge}[i,j]$ lists the edge types along the first shortest path found, padded to length $K$. Figure~\ref{fig:matrix} visualizes $\mathcal{M}_{rel}$ at node level for one query; Appendix~\ref{app:linking-rules} gives the matching rules.}

\end{enumerate}

\noindent\paragraph{An Illustrative Example:} {for the question ``Find the names of singers who are older than the average age of all singers'', a rationale may read: $C_1$ ``find singers in the singer table''; $C_2$ ``keep singers older than the average age of all singers''; $C_3$ ``select their name''. Then, $[C_1]$ is linked to \texttt{T:singer} and the question words \textit{find} and \textit{singers}; $[C_2]$ to \texttt{C:age} (and \texttt{T:singer}), and the question words \textit{older}, \textit{average} and \textit{age}; $[C_3]$ to \texttt{C:name}; and the \texttt{REL\_STEP\_FLOW} chains $[C_1]\rightarrow[C_2]\rightarrow[C_3]$. The comparison with an aggregate ($[C_2]$) and the final projection ($[C_3]$) thus become separate nodes in a fixed order, which mirrors the nested query the parser has to produce.} 

\subsection{Training: Structured Routing Supervision}

iCoT-SQL leverages the constructed heterogeneous CoT graph for training-time structural supervision.
For each training example, the rationale is generated once offline, and $\mathcal{M}_{rel}$, $\mathcal{M}_{dist}$ and $\mathcal{P}_{edge}$ are precomputed as described above.

Given the token-level relation matrix, we present an attention-driven engine that actively learns valid routing paths. Standard self-attention mechanisms rely exclusively on content-based inner products $\mathbf{Q}\mathbf{K}^T$, which remain blind to topological relations. To address this, we reformulate the attention layer to dynamically learn structural routing trajectories by transforming the graph tensors into parameterized, trainable path biases. For any given token pair, $(i, j)$, and a specific attention head, the routing engine defines three structural bias terms: the relation-, distance- and path-aware attention biases, which have been used by the existing graph-based parsers \cite{wang2020rat,qi2022rasat,gong2024graph}: 

\begin{table*}[t]
\caption{Main comparative evaluation results: iCoT-SQL runs the basic-CoT setting of its backbone, the T5 model; the Params column lists the size of backbone, and for iCoT-SQL, it lists the sizes of both parser and CoT generator (connected by +).}
\centering

\small
\setlength{\tabcolsep}{3.5pt}

\begin{tabular}{@{}lccccccc@{}}
\toprule

\textbf{Method/Model} & \textbf{Params} & \multicolumn{2}{c}{\textbf{Spider}} & \multicolumn{2}{c}{\textbf{BIRD}} & \textbf{Syn} & \textbf{Realistic} \\
\cmidrule(lr){3-4} \cmidrule(lr){5-6}

& & \textbf{EM} & \textbf{EX} & \textbf{EM} & \textbf{EX} & \textbf{EX} & \textbf{EX} \\
\midrule

\multicolumn{8}{l}{\textit{\textbf{Panel A: Compact Parameter Scale ($\sim$3B)}}} \\

T5-3B (Base) & 3B & 64.2 & 66.8 & 28.5 & 31.2 & 59.4 & 63.2 \\

RASAT (T5-3B) & 3B & - & 70.5 & - & 38.7 & - & - \\

DCG-SQL (Llama-3.2-3B) & 3B & 66.7 & \textbf{74.7} & - & - & 60.9 & 68.5 \\

GRL-SQL (T5-3B) & 3B & 66.5 & 69.2 & 35.8 & 38.2 & 68.2 & 72.8 \\

\textbf{\textbf{iCoT-SQL (T5-3B)}} & {3B+3B} & \textbf{70.8} & 73.7 & \textbf{39.5} & \textbf{42.1} & \textbf{73.5} & \textbf{77.2} \\
\midrule

\multicolumn{8}{l}{\textit{\textbf{Panel B: Larger Parameter Scale \textbf{($\sim$7B/8B/11B)}}}} \\

T5-11B (Base) & 11B & 68.6& 71.2 & 32.6 & 35.4 & 63.5 & 67.6 \\
Llama-3-8B + CoT & 8B & 65.2 & 68.5 & 34.7 & 36.4 & 58.4 & 62.3 \\

DeepSeek-Coder-7B & 7B & \textbf{76.3} & 79.4 & 39.2 & 44.8 & 70.5 & 74.8 \\

DCG-SQL (Llama-3.1-8B) & 8B & 72.9 & \textbf{82.1} & - & 42.2 & 59.7 & 75.8 \\

GRL-SQL (\textbf{T5-11B}) & 11B & 71.8 & 74.5 & 40.1 & 42.8 & 71.4 & 75.6 \\

\textbf{\textbf{iCoT-SQL (\textbf{T5-11B})}} & {\textbf{11B+11B}} & 76.1 & 78.9 & \textbf{44.2} & \textbf{46.1} & \textbf{76.3} & \textbf{81.1} \\
\bottomrule
\end{tabular}
\label{tab:main_results}
\end{table*}

\begin{table*}[t]
\caption{Performance comparison of iCoT-SQL (basic-setting), iCoT-SQL (enhanced-setting) and  OmniSQL-7B: iCoT-SQL (T5-3B CoT) and iCoT-SQL (T5-11B CoT) denote the basic setting, which uses the corresponding T5 backbone for CoT generation; iCoT-SQL (OmniSQL-7B CoT) denotes the enhanced setting, which uses the OmniSQL-7B model for CoT generation. }
\centering

\small
\setlength{\tabcolsep}{3.5pt}

\begin{tabular}{@{}lccccccc@{}}
\toprule

\textbf{Method/Model} & \textbf{Params} & \multicolumn{2}{c}{\textbf{Spider}} & \multicolumn{2}{c}{\textbf{BIRD}} & \textbf{Syn} & \textbf{Realistic} \\
\cmidrule(lr){3-4} \cmidrule(lr){5-6}

& & \textbf{EM} & \textbf{EX} & \textbf{EM} & \textbf{EX} & \textbf{EX} & \textbf{EX} \\
\midrule

\multicolumn{8}{l}{\textit{\textbf{T5-3B backbone}}} \\

iCoT-SQL (T5-3B CoT) & {3B+3B} & 70.8 & 73.7 & 39.5 & 42.1 & 73.5 & 77.2 \\

\textbf{\textbf{iCoT-SQL (OmniSQL-7B CoT)}} & {3B+7B} & \textbf{74.2} & \textbf{77.3} & \textbf{48.6} & \textbf{51.8} & \textbf{76.1} & \textbf{80.4} \\
\midrule

\multicolumn{8}{l}{\textit{\textbf{\textbf{T5-11B} backbone}}} \\

iCoT-SQL (T5-11B CoT) & {11B+11B} & 76.1 & 78.9 & 44.2 & 46.1 & 76.3 & 81.1 \\

\textbf{\textbf{iCoT-SQL (OmniSQL-7B CoT)}} & {\textbf{11B+7B}} & \textbf{80.5} & \textbf{83.3} & \textbf{55.4} & \textbf{58.4} & \textbf{78.2} & \textbf{83.6} \\
\midrule

\multicolumn{8}{l}{\textit{\textbf{Reference Model}}} \\

OmniSQL-7B & 7B & 78.4 & 81.2 & 53.2 & 56.1 & 77.8 & 82.4 \\
\bottomrule
\end{tabular} 

\label{tab:cot_comparison}
\end{table*}

\begin{enumerate}
    \item \textbf{Single-Hop Relation Bias ($\phi$):} The discrete relation type ID from $\mathcal{M}_{rel}[i,j]$ is mapped through a learnable embedding layer:
    \begin{equation}
        \phi(r_{i,j}) = \mathbf{W}_{\phi} \cdot \text{one\_hot}(\mathcal{M}_{rel}[i, j])
    \end{equation}
    where $\mathbf{W}_{\phi}$ is a trainable parameter matrix.
    
    \item \textbf{Topological Distance Bias ($\omega$):} The shortest distance from $\mathcal{M}_{dist}[i,j]$ is bucketed and mapped to a scalar bias. Unreachable nodes (distance $> K$) are assigned to a penalty bucket:
    \begin{equation}
        \omega(d_{i,j}) = \text{Embedding}_{dist}(\mathcal{M}_{dist}[i,j])
    \end{equation}
    
    \item \textbf{Multi-Hop Path Routing Bias ($\eta$):} To empower the model to actively evaluate and learn the logical validity of entire reasoning trajectories between token pairs $(i, j)$, the routing engine parameterizes the joint semantic representation of edge types along the shortest path ($\text{SP}$). Utilizing a trainable weight matrix $\mathbf{W}_\eta$, the attention kernel dynamically learns which multi-hop trajectories represent sound database navigation paths:
    \begin{equation}
        \eta(\text{SP}(i,j)) = \frac{1}{|\text{SP}(i,j)|} \sum_{k \in \text{SP}(i,j)} \mathbf{W}_{\eta} \cdot \text{emb}(k)
    \end{equation}
    {where $\text{SP}(i,j)=\mathcal{P}_{edge}[i,j]$ and $\text{emb}(k)$ embeds edge type $k$.}
\end{enumerate}

Ultimately, the graph-routing attention logit $A_{i,j}^{\prime}$ before the Softmax operation is formulated as:
\begin{equation}
\begin{split}
    A_{i,j}^{\prime} &= \frac{(\mathbf{h}_{i}\mathbf{W}_{Q})(\mathbf{h}_{j}\mathbf{W}_{K} + \phi(r_{i,j}))^{T}}{\sqrt{d_{k}}} \\
    &\quad + \omega(d_{i,j}) + \eta(\text{SP}(i,j))
\end{split}
\end{equation}

{It is noteworthy that iCoT-SQL does not change the form of these biases; it only changes the graph on which they are computed, so that relation types, distances and paths now include the CoT nodes and edges. The biases are trained only through the SQL likelihood in Eq.~(1); we use no separate routing loss or path-level labels. Therefore, in iCoT-SQL, routing is learned implicitly: gradient descent increases the offsets of relation types, distances and paths that help predict the gold SQL and decreases the others, and token pairs more than $K$ hops apart share a single penalty bucket. The graph fixes which paths exist; the learned biases decide how much attention flows along each of them.} 

{It is also noteworthy that iCoT-SQL's graph extension changes what these biases can express. With \texttt{REL\_COT\_LINK} as a relation type, $\phi$ can learn how strongly the tokens of a step should attend to the schema items the step names, and vice versa. With paths through reasoning nodes, $\eta$ can tell a question word that reaches a column through a reasoning step (e.g., \textit{older} $\rightarrow [C_2] \rightarrow$ \texttt{C:age}, path \texttt{REL\_COT\_LINK}, \texttt{REL\_COT\_LINK}) from one that reaches it only through lexical matching. In comparison, neither kind of these signals exists in the graphs constructed by previous work (e.g., GRL-SQL), because they contains no reasoning steps.}

 During training, the full reasoning topology---question,
schema, and CoT reasoning nodes with their typed edges---is materialized, and the routing biases
($\phi$, $\omega$, $\eta$) are optimized under this topology-augmented supervision.

\subsection{Inference: Ad-hoc Reasoning Routing}

At inference time,
the pipeline runs in three stages: 1) a dedicated rationale generator---the same one used
to construct the training-time rationales---first produces a short step-level rationale for the input
question and schema; 2) the reasoning topology is then instantiated with the corresponding CoT nodes
and edges; 3) the fine-tuned parser decodes the target SQL over the full topology. Note that the
parser's decoder is trained solely on SQL targets and never emits rationales itself. {Compared with GRL-SQL, the only additional inference steps are generating the rationale and adding its CoT nodes and edges to the graph; the parser itself has the same architecture as GRL-SQL.}

{It is noteworthy that training-time rationales are generated once, offline, by a separate generator whose weights are independent of the parser, so that the routing biases can be optimized against a fixed reasoning topology. At inference, the same generator writes the rationale for each test question. However, when writing training rationales, our default implementation supposes that the generator is shown the gold SQL as privileged context, whereas test-time rationales are written from the question and schema alone. We have measured the effect of this difference with a gold-free variant ({Appendix~\ref{app:controls}}). Our experiments show that the gold-free variant, with less reliable CoT, can similarly achieve improved performance; at the same time, not surprisingly, a stronger generator yields a more accurate CoT graph and, accordingly, higher parsing accuracy (Table~\ref{tab:cot_comparison}).}

\section{Empirical Study}

\subsection{Experimental Setup}

To rigorously evaluate the efficacy of our proposed approach, we conduct experiments on two widely used and highly challenging, large-scale Text-to-SQL benchmarks: Spider \cite{yu2018spider} and BIRD. Spider evaluates zero-shot generalization across complex, cross-domain databases, alongside it, we also evaluate on two standard robustness variants: Spider-Syn \cite{gan2021robustnesstexttosqlmodelssynonym} and Spider-Realistic \cite{deng2021structure} to test resilience against synonyms and realistic perturbations. BIRD further escalates the difficulty by introducing massive, noisy databases and external domain knowledge, which serve to trigger hallucination cascades in traditional linear reasoning. As usual, we use Execution Accuracy (EX) as the primary evaluation metric and the exact-set match (EM) as the complementary metric. All results are on the validation sets.

{
\paragraph{Compared methods:} We have implemented our approach using both compact T5-3B and deeper T5-11B architectures \cite{raffel2020exploring} as backbones to evaluate it across different parameter scales. We compare it with the following three categories of existing alternatives: 1) \textit{Linear text-sequence methods}: the fine-tuned T5-3B and T5-11B backbones, which map question and schema directly to SQL, and the decoder-only LLMs of similar scales with free-form CoT (Llama-3-8B + CoT \cite{grattafiori2024llama}, DeepSeek-Coder-7B \cite{guo2024deepseek}); they represent the mainstream linear reasoning methods; 2) \textit{Graph-based methods}: GRL-SQL \cite{gong2024graph} and RASAT \cite{qi2022rasat}, which encode question--schema space with static attention biases but do not model the CoT process; they were implemented on the same backbones, i.e. T5-3B and T5-11B as our approach, thus the closest baselines to our design; 3) \textit{Recent similar-scale systems}: DCG-SQL \cite{lee2025dcg}, which retrieves demonstrations with contextual schema-link graphs. Since the original source code of the closest alternative, GRL-SQL, is not publicly available, we have independently re-implemented their solution to fulfill rigorous comparison.
} 

\paragraph{Implementation details:} 
For fair comparison, in the basic-CoT setting, our iCoT-SQL uses the original un-finetuned backbones (T5-3B or T5-11B) to generate CoT, and then leverages the generated CoTs to construct internalized CoT graphs and fine-tune the backbones. To demonstrate the efficacy of enhanced CoT graph, 
we have also implemented an enhanced-CoT setting, in which our iCoT-SQL leverages the stronger model of OmniSQL-7B for CoT generation, but fine-tunes the same T5 backbones for SQL parsing.  
In both settings, at the training phase, for every training example, the CoT generator writes rationale offline; the generator is shown the gold SQL as privileged context and asked to explain, step by step, how the question maps to that SQL. These rationales stay fixed throughout parser training. At the inference phase, the same generator writes a rationale for a question, schema and evidence, but without gold SQL. To verify that the efficacy of iCoT-SQL does not depends on privileged context, we have also implemented a variant of iCoT-SQL whose training rationales are written without gold SQL. Due to space limit, more details on models, prompts and protocol are presented in Appendix~\ref{app:teacher-rationale}.

In our implementations, {T5-3B/11B (Base)}, GRL-SQL, RASAT, and iCoT-SQL are fine-tuned (or reproduced) on each benchmark's training split, while Llama-3-8B+CoT, DeepSeek-Coder-7B, DCG-SQL, and OmniSQL-7B \cite{li2025omnisql} are evaluated off-the-shelf under their original protocols. Due to space limit, we detail more implementation information in{ }Appendix~\ref{sec:appendix_training_setup}. Since the performance fluctuations of different runs are very marginal, as usual, we report the results averaged over five runs. 

The rest of this section is organized as follows: Subsection~\ref{sec:main-results} presents the main comparative results; Subsection~\ref{sec:ablation-study} presents the evaluation results of our ablation study; Subsection~\ref{sec:error-analysis} presents the evaluation results of error analysis, quantifying the queries benefiting most from internalized CoT. {Due to space limit, the evaluation results on the inference cost of iCoT-SQL are presented in Appendix~\ref{app:inference-efficiency}, which show that in terms of token consumption and response latency, explicit CoT generation adds only marginal overhead over the existing graph-based methods, and iCoT is more efficient than the existing encoder-only models with free-form CoT.} 

\subsection{Main Results}
\label{sec:main-results}

 The detailed evaluation results of the basic-CoT and enhanced-CoT settings are presented in Tables~\ref{tab:main_results} and~\ref{tab:cot_comparison}, respectively. It can be observed that in the basic setting, where iCoT-SQL only leverages the original backbones for CoT generation, iCoT-SQL outperforms all the alternatives built on the same T5 backbones. At the 3B scale, it improves over its closest alternative, GRL-SQL, by 4.5 and 3.9 points in terms of EX on Spider and BIRD respectively, and by 5.3 and 4.4 points on Spider-Syn and Spider-Realistic respectively; it also exceeds the graph-based method of RASAT by 3.2 and 3.4 points in terms of EX on Spider and BIRD respectively. The evaluation results on the 11B scale are similar. iCoT-SQL consistently outperforms GRL-SQL on the four datasets. 
 {
Finally, at both scales of T5 backbone, while the performance of iCoT-SQL is competitive compared with DCG-SQL and DeepSeek-Coder on the easiest Spider workload, it achieves considerably better performance than them on the more challenging workloads of BIRD, Spider-Syn and Spider-Realistic. These  comparison results clearly demonstrate the efficacy of iCoT-SQL, especially on more challenging schema linking tasks. 
 }

{
 As shown in Table~\ref{tab:cot_comparison}, if leveraging the enhanced model of OmniSQL-7B for CoT generation, iCoT-SQL achieves considerably improved performance, demonstrating the important role of CoT. Using the same backbones, the performance of iCoT-SQL improves 3.6 and 9.7 points in terms of EX on Spider and BIRD respectively at the 3B scale, and by 4.4 and 12.3 points at the 11B scale. With the enhanced OmniSQL-7B rationales, the T5-11B parser reaches 58.4\% EX on BIRD, even higher than OmniSQL-7B itself (56.1\%). These results clearly demonstrate the efficacy of enhanced CoT graph.
}

\begin{table*}[t]
\caption{Evaluation on the isolated effect of the internalized CoT: all rows use the same T5 backbone and the same CoT, generated by the un-finetuned T5 backbone (basic-CoT setting); both RASAT and GRL-SQL receive the CoT as plain input text, whereas iCoT-SQL internalizes it as graph nodes and edges.}

\centering
\small
\setlength{\tabcolsep}{3.5pt}
\begin{tabular}{@{}lccccccc@{}}
\toprule
\textbf{Method/Model} & \textbf{Params} & \multicolumn{2}{c}{\textbf{Spider}} & \multicolumn{2}{c}{\textbf{BIRD}} & \textbf{Syn} & \textbf{Realistic} \\
\cmidrule(lr){3-4} \cmidrule(lr){5-6}
& & \textbf{EM} & \textbf{EX} & \textbf{EM} & \textbf{EX} & \textbf{EX} & \textbf{EX} \\
\midrule
\multicolumn{8}{l}{\textit{\textbf{T5-3B backbone}}} \\
{RASAT + CoT (T5-3B)} & {3B+3B} & {67.9} & {71.9} & {37.2} & {40.0} & {69.8} & {74.3} \\
{GRL-SQL + CoT (T5-3B)} & {3B+3B} & {67.6} & {70.6} & {36.9} & {39.5} & {69.4} & {73.9} \\
\textbf{iCoT-SQL (T5-3B)} & 3B+3B & \textbf{70.8} & \textbf{73.7} & \textbf{39.5} & \textbf{42.1} & \textbf{73.5} & \textbf{77.2} \\
\midrule
\multicolumn{8}{l}{\textit{\textbf{T5-11B backbone}}} \\
{RASAT + CoT (T5-11B)} & {11B+11B} & {73.1} & {76.0} & {41.3} & {44.2} & {72.9} & {77.0} \\
{GRL-SQL + CoT (T5-11B)} & {11B+11B} & {72.8} & {75.7} & {41.0} & {43.9} & {72.6} & {76.8} \\
\textbf{iCoT-SQL (T5-11B)} & 11B+11B & \textbf{76.1} & \textbf{78.9} & \textbf{44.2} & \textbf{46.1} & \textbf{76.3} & \textbf{81.1} \\
\bottomrule
\end{tabular}
\label{tab:cot-isolated}
\end{table*}

 \noindent\textbf{Isolated effect of internalized CoT:} to isolate the contribution of internalized CoT, we have also compared the performance of iCoT-SQL with two mainstream graph-based methods, RASAT and GRL-SQL, using the same backbones and CoTs. In this rigorous setting, RASAT and GRL-SQL are provided with the same CoTs as iCoT-SQL; the only difference is that RASAT and GRL-SQL receive CoT prompts, while iCoT-SQL models CoT reasoning routes into its encoder. Our experiments generate the CoT prompts by the un-finetuned T5-3B or T5-11B. The detailed evaluation results are presented in Table~\ref{tab:cot-isolated}. 
It can be observed that encoding the CoT as a graph is considerably more effective than feeding it as plain text. Since iCoT-SQL is built upon GRL-SQL, the clearest comparison is a three-step ladder on the same parser: GRL-SQL without CoT (Table~\ref{tab:main_results}), GRL-SQL with the CoT as plain text, and iCoT-SQL, which encodes the same CoT as graph nodes and edges. At the 3B scale, Spider EX rises from 69.2 to 70.6 with the CoT as text (+1.4) and to 73.7 with the CoT as a graph (a further +3.1); BIRD EX rises from 38.2 to 39.5 (+1.3) and then to 42.1 (a further +2.6). At the 11B scale, the same ladder gives 74.5 $\rightarrow$ 75.7 $\rightarrow$ 78.9 on Spider (+1.2, then +3.2) and 42.8 $\rightarrow$ 43.9 $\rightarrow$ 46.1 on BIRD (+1.1, then +2.2). RASAT follows the same pattern: at the 3B scale, the CoT as text adds 1.4/1.3 EX points on Spider/BIRD, and iCoT-SQL is a further 1.8/2.1 points higher. {Because all variants receive the same CoT from the same generator and run the same number of forward passes, the performance gain of iCoT-SQL over GRL+CoT and RASAT+CoT can only be attributed to internalized CoT.}

\subsection{Ablation Study}
\label{sec:ablation-study}

\begin{table}[t]
\caption{{Ablation study on the Spider and BIRD in the basic setting, using the T5-3B backbone: each row removes one component from the full model and retrains it; the performance is measured in terms of EX, and parentheses give the drop relative to the full model.}}
\centering
\small
\setlength{\tabcolsep}{4pt}
{
\begin{tabular}{@{}lcc@{}}
\toprule
\textbf{Variant} & \textbf{Spider EX} & \textbf{BIRD EX} \\
\midrule
\textbf{iCoT-SQL (full model)} & \textbf{73.7} & \textbf{42.1} \\
\midrule
$-$ CoT nodes \& all CoT edges & 70.2 \dn{3.5} & 38.9 \dn{3.2} \\
$-$ \texttt{REL\_COT\_LINK} only & 72.7 \dn{1.0} & 41.1 \dn{1.0} \\
$-$ \texttt{REL\_STEP\_FLOW} only & 73.0 \dn{0.7} & 41.5 \dn{0.6} \\
\midrule
$-$ single-hop relation bias $\phi$ & 71.4 \dn{2.3} & 39.7 \dn{2.4} \\
$-$ topological distance bias $\omega$ & 72.6 \dn{1.1} & 40.8 \dn{1.3} \\
$-$ multi-hop path bias $\eta$ & 71.9 \dn{1.8} & 40.3 \dn{1.8} \\
\bottomrule
\end{tabular}}
\label{tab:ablation-main}
\end{table}

{
This subsection conducts an ablation study to validate the necessity of each structural component in the internalized CoT graph. The evaluated components include: 1) the CoT nodes together with their connected edges; 2) each of the two CoT-specific edge types, \texttt{REL\_COT\_LINK} and \texttt{REL\_STEP\_FLOW}; and 3) each of the three structural biases, $\phi$, $\omega$ and $\eta$.} In the ablation study, we remove each component and report the performance of ablated iCoT-SQL. The detailed evaluation results are presented in Table~\ref{tab:ablation-main}.

It can be observed that not surprisingly, removing the CoT nodes and their connected edges costs the considerable performance degradation, 3.5/3.2 EX points on Spider/BIRD, bringing the performance down to the level of the existing graph-based methods (cf.\ RASAT and GRL-SQL in Table~\ref{tab:main_results}). It clearly demonstrates the efficacy of explicitly encoding CoT. On the finer granularity, among the CoT edges, removing \texttt{REL\_COT\_LINK}, which connects each reasoning step to the question words and schema items it mentions, costs more than removing the sequential \texttt{REL\_STEP\_FLOW} edges (1.0/1.0 vs.\ 0.7/0.6 points). It demonstrates that performance gains of iCoT-SQL mainly come from grounding steps in the schema, less from encoding their order. Finally, {Among the bias terms, removing the single-hop relation bias $\phi$ costs the most (2.3/2.4), followed by the multi-hop path bias $\eta$ (1.8/1.8) and the distance bias $\omega$ (1.1/1.3).}

\begin{table}[t]
\caption{Fine-grained Execution Accuracy (EX) Breakdown across Different Difficulty Levels on the Spider dataset: the Overall EX is the weighted average based on the query distribution; the numbers in parentheses denote the numbers of questions per level.}
\footnotesize
  \centering
  \setlength{\tabcolsep}{2.5pt}
  \begin{tabular}{@{}lccccc@{}}
    \toprule
    \bf Method / Model & \bf Easy & \bf Medium & \bf Hard & \bf Extra & \bf Overall \\
    & {(248)} & {(446)} & {(174)} & {(166)} & \\
    \midrule
    T5-3B (Base) & 83.6 & 72.5 & 56.3 & 38.1 & 66.8 \\
    GRL-SQL (T5-3B) & 84.4 & 74.3 & 60.9 & 42.1 & 69.2 \\
    \bf iCoT-SQL (T5-3B CoT) & \bf 85.6 & \bf 78.2 & \bf 68.4 & \bf 50.0 & \bf 73.7 \\
    \bf iCoT-SQL (OmniSQL-7B CoT) & \bf 87.6 & \bf 82.5 & \bf 72.4 & \bf 53.7 & \bf 77.3 \\
    \midrule
    GRL-SQL (T5-11B) & 87.2 & 79.1 & 67.8 & 50.8 & 74.5 \\
    \bf iCoT-SQL (T5-11B CoT) & \bf 89.2 & \bf 83.6 & \bf 73.5 & \bf 57.1 & \bf 78.9 \\
    \bf iCoT-SQL (OmniSQL-7B CoT) & \bf 91.6 & \bf 88.4 & \bf 81.0 & \bf 60.2 & \bf 83.3 \\
    \bottomrule
  \end{tabular}
  \label{tab2}
\end{table}

\subsection{Error Analysis}
\label{sec:error-analysis}

For error analysis, we have broken the EX results of the Spider and BIRD down by difficulty categories. The detailed results on the Spider are shown in Table~\ref{tab2}. The evaluation results on BIRD are similar, but omitted here due to space limit. They can be found in Appendix~\ref{app:scalability}. 
It can be observed that at both 3B and 11B scales, iCoT-SQL gain over GRL-SQL grows with difficulty: at the 3B scale, it is +1.2, +3.9, +7.5 and +7.9 points on Easy, Medium, Hard and Extra-Hard queries respectively; at the 11B scale, it is +2.0, +4.5, +5.7 and +6.3. It is noteworthy that Hard and Extra-Hard queries, which involve more joins, nesting and set operations, make up 33\% of the validation set but account for 56\% (3B) and 45\% (11B) of the overall gain.   

\noindent\textbf{A Case Study:} consider a real example: \textit{``Find the names of singers who are older than the average age of all singers.''} Existing graph-based approaches (e.g., GRL-SQL) effectively encode the static database schema and establish direct alignment links between Question (Q) and Schema (S) nodes. While it correctly identifies that the query token ``singer'' matches the \texttt{T:singer} table and ``age'' matches the \texttt{C:age} column, it remains largely agnostic to the dynamic reasoning process. No structure in its constructed graph represents the order of operations. As a result, it may produce syntactically illegal flat queries, e.g. \texttt{SELECT Name FROM singer WHERE age > AVG(age)}, failing to recognize the sequential necessity of an independent subquery.

{In contrast, the rationale of iCoT-SQL splits these operations into three ordered nodes (Figure~\ref{fig:matrix}): 1) $[C_1]$, ``compute the average age of all singers'', is attached to \texttt{T:singer} and \texttt{C:age}: it is a complete computation over the whole table, i.e., the inner query \texttt{SELECT AVG(age) FROM singer}; 2) $[C_2]$, ``keep singers who are older than this average age'', is attached to \texttt{C:age} again, but as a row-wise comparison that consumes the result of $[C_1]$; the edge $[C_1]\rightarrow[C_2]$ states that the average is complete before the comparison starts, so it enters the comparison as a single value; 3) $[C_3]$, ``return the names of these singers'', is the step that fixes the outer query: it is attached to \texttt{C:name} and follows $[C_2]$, so the projection applies only to the rows kept by $[C_2]$, not to the rows over which $[C_1]$ averaged. Based on the reasoning path of $[C_1]\rightarrow [C_2]\rightarrow [C_3]$, the iCoT-SQL generates the correct nested query.}

\section{Conclusion}

In this paper, we have proposed a novel approach of iCoT-SQL to structurally incorporate intermediate reasoning steps into graph-based Text-to-SQL parsing. Instead of treating
CoT rationales as linear text, iCoT-SQL represents step-wise
reasoning units as graph nodes and grounds them to schema elements
through typed links. Our experiments on benchmark datasets show that such structural grounding provides a useful inductive bias beyond the rationale content itself, especially on complex queries.

For future work, the approach of internalized CoT can be refined in the following two perspectives: 

\begin{itemize}

\item The explicit materialization of graphs may pose a context window bottleneck for colossal databases. For extremely large real-world schema encompassing tens of thousands of columns, linearizing the database elements alongside discrete Chain-of-Thought nodes into a one-dimensional sequence risks exceeding the maximum context window limits of compact pre-trained language models. One of future work is to investigate dynamic sub-graph pruning mechanism, which can effectively filter out topologically isolated schema components prior to relation matrix construction.

\item The CoT graph inherits the errors of the rationale. In the current iCoT-SQL implementation, CoT edges are built deterministically, so a wrong step (e.g., a wrong table) is encoded rather than corrected; it has neither rationale verifier nor route-level supervision. How to improve the accuracy of CoT graph by Verifying rationales, or building the graph from several candidate rationales, is topic worthy of future investigation.

\end{itemize}

\bibliographystyle{ACM-Reference-Format}
\bibliography{refs}

\appendix

\setcounter{secnumdepth}{2}

\section{Rationale Generation and Inference Protocol}

\subsection{Rationale Generation Protocol}
\label{app:teacher-rationale}

{As described in the Experimental Setup}, the same frozen rationale generator is used at training and at
inference: a prompted backbone (T5-3B or T5-11B) in the {basic-CoT} setting, and
OmniSQL-7B~\cite{li2025omnisql} in the {enhanced-CoT} setting. {In both cases the generator is disjoint from the fine-tuned parser and is never updated during parser training.} Training-time rationales are
written offline, once per training example, and held fixed throughout parser training; for
this training-time pass only, the generator is additionally shown the gold SQL query as
privileged context and asked to produce step-level reasoning units aligned with it. At
inference the same generator produces rationales from the question and schema alone,
without gold SQL. The training-time prompt template is shown below.
\begin{quote}
Given the database schema, evidence, natural language question, and gold
SQL query, explain the reasoning process that maps the question to the
SQL. Write the explanation as a sequence of concise reasoning steps.
Each step should mention the relevant tables, columns, values, joins, or
conditions when applicable.
\end{quote}
{At inference, and for the gold-free variant ({Table~\ref{tab:controls}b}), the generator receives the same template without the gold SQL:}
\begin{quote}
{Given the database schema, evidence, and natural language question, explain the reasoning process needed to write the SQL query. Write the explanation as a sequence of concise reasoning steps. Each step should mention the relevant tables, columns, values, joins, or conditions when applicable.}
\end{quote}
{Rationales are decoded greedily, so the same input always yields the same rationale. The output is split into steps at line breaks and step enumerators (e.g., ``Step 1:'', ``1.''), or at sentence boundaries if it is a single paragraph; empty steps are dropped.}

\section{Graph Construction Details}
\label{app:graph-details}

\begin{algorithm}[t]

\caption{{Heterogeneous CoT graph construction}}
\label{alg:graph}
\begin{algorithmic}[1]
\REQUIRE question $\mathcal{Q}$ (with evidence $\mathcal{E}$), schema $\mathcal{S}=\langle\mathcal{T},\mathcal{C}\rangle$, rationale from the frozen generator, hop bound $K$
\ENSURE $\mathcal{M}_{rel}$, $\mathcal{M}_{dist}$, $\mathcal{P}_{edge}$
\STATE Split the rationale into steps $\mathcal{C}_{step}=\{c_1,\dots,c_m\}$
\STATE Serialize $\mathcal{Q}\rightarrow[\text{QNode}]\rightarrow[C_1]\,c_1\cdots[C_m]\,c_m\rightarrow[\text{CNode}]\rightarrow\mathcal{S}\rightarrow[\text{SNode}]$; record $\mathrm{span}(u)$ for every node $u$
\STATE Add schema edges: \texttt{BELONGS\_TO}, \texttt{PRIMARY\_KEY}, \texttt{FOREIGN\_KEY}
\FOR{each table or column $s$ in $\mathcal{S}$}
  \STATE Add \texttt{LINK\_EXACT} / \texttt{LINK\_PARTIAL} / \texttt{LINK\_VALUE} edges between $s$ and the question nodes that match it
  \FOR{$i=1$ \TO $m$}
    \IF{step $c_i$ matches $s$ (exact, partial or value)}
      \STATE Add \texttt{COT\_LINK} between $[C_i]$ and $s$
    \ENDIF
  \ENDFOR
\ENDFOR
\FOR{$i=1$ \TO $m$}
  \STATE Add \texttt{COT\_LINK} between $[C_i]$ and each question node whose word occurs in $c_i$
  \IF{$i<m$}
    \STATE Add \texttt{STEP\_FLOW} edge $[C_i]\rightarrow[C_{i+1}]$
  \ENDIF
\ENDFOR
\STATE Add \texttt{GLOBAL\_Q/C/S} edges between each proxy node and the nodes of its segment
\STATE $\mathcal{M}_{rel}[i,j]\leftarrow$ type of the edge from the node of token $i$ to the node of token $j$ (\textsc{none} if absent)
\STATE Bounded BFS ($\le K$ hops) on the undirected graph of $\mathcal{M}_{rel}\neq$ \textsc{none} $\Rightarrow$ $\mathcal{M}_{dist}$, $\mathcal{P}_{edge}$
\RETURN $\mathcal{M}_{rel}$, $\mathcal{M}_{dist}$, $\mathcal{P}_{edge}$
\end{algorithmic}
\textit{\footnotesize Edge names omit the \textnormal{\texttt{REL\_}} prefix; value links apply to columns only.}
\end{algorithm}

\subsection{Complete Edge Schema}
\label{app:edge-schema}

Table~\ref{tab:full-edge-schema} lists the complete set of typed edges
used in our heterogeneous graph construction.

\begin{table*}[t]
\centering
\small
\caption{Complete definition of typed edges used in the heterogeneous graph.}
\label{tab:full-edge-schema}
\begin{tabularx}{\textwidth}{@{}l l l X@{}}
\toprule
\textbf{Category} & \textbf{Edge type} & \textbf{Source $\rightarrow$ Target} & \textbf{Description} \\
\midrule
Schema internal &
\texttt{REL\_BELONGS\_TO} &
Column $\rightarrow$ Table &
Links a column to its table. \\

Schema internal &
\texttt{REL\_PRIMARY\_KEY} &
Table $\rightarrow$ Column &
Links a table to its primary key column. \\

Schema internal &
\texttt{REL\_FOREIGN\_KEY} &
Column $\rightarrow$ Column &
Links a foreign key to the referenced primary key. \\

Schema linking &
\texttt{REL\_LINK\_EXACT} &
{Question} $\leftrightarrow$ Schema &
Exact normalized string match. \\

Schema linking &
\texttt{REL\_LINK\_PARTIAL} &
{Question} $\leftrightarrow$ Schema &
Sub-word match with minimum length threshold. \\

Value linking &
\texttt{REL\_LINK\_VALUE} &
{Question} $\leftrightarrow$ Column &
Candidate value verified by SQLite query. \\

CoT reasoning &
\texttt{REL\_COT\_LINK} &
Reasoning node $\leftrightarrow$ Schema{/Question} &
Links a reasoning unit to the schema item it refers to{ (exact, partial or value match) and to the question words it contains}. \\

CoT reasoning &
\texttt{REL\_STEP\_FLOW} &
Reasoning node $\rightarrow$ Reasoning node &
Preserves the order of adjacent reasoning units. \\

Global node &
\texttt{REL\_GLOBAL\_Q} &
Question proxy $\leftrightarrow$ Question token &
Aggregates global question information. \\

Global node &
\texttt{REL\_GLOBAL\_S} &
Schema proxy $\leftrightarrow$ Schema item &
Aggregates global schema information. \\

Global node &
\texttt{REL\_GLOBAL\_C} &
CoT proxy $\leftrightarrow$ Reasoning node &
Aggregates global reasoning information. \\

\bottomrule
\end{tabularx}
\end{table*}

\subsection{Lexical and Value Linking Rules}
\label{app:linking-rules}

\paragraph{Exact matching.}
We normalize both schema names and textual spans by lowercasing and
removing punctuation. An exact link is added when a normalized table or
column name exactly appears in the question or in a reasoning unit.

\paragraph{Partial matching.}
For partial matching, we split schema names into sub-words using
underscores and whitespace. A partial link is established if a sub-word
has length at least three characters and exactly occurs in the question
or in a reasoning unit.

\paragraph{Value linking.}
Value linking is performed in a retrieve-and-verify manner. We first
extract candidate value mentions using regular expressions, including
quoted strings, numerical expressions, and alphabetic spans with a
minimum length. We then issue lightweight SQLite queries to verify whether
a candidate value occurs in a database column. A \texttt{REL\_LINK\_VALUE}
edge is added only for verified matches.

\paragraph{Step links.}
{The three rules above are also applied to the text of each reasoning step; a match between step $c_i$ and a schema item yields a \texttt{REL\_COT\_LINK} edge between $[C_i]$ and that item (rather than a \texttt{REL\_LINK\_*} edge). In addition, $[C_i]$ is linked by \texttt{REL\_COT\_LINK} to every question word, other than a stop word, whose normalized form occurs in $c_i$.}

\section{Training Setup and Hyperparameters}
\label{sec:appendix_training_setup}
For graph construction, multi-hop topological distances are bounded to a maximum of 4 hops ($K=4$) to balance computational efficiency and structural coverage. The models are trained using the Adafactor optimizer with a learning rate of 5e-5 and an effective batch size of 64. To prevent the structural encoding parameters from drifting aggressively during the early stages of training, we employ a two-stage freeze strategy: the graph structure parameters are frozen alongside the backbone for the first 2 epochs, followed by full-parameter fine-tuning.

All computational experiments, including model training and inference, were conducted on a single server equipped with two NVIDIA A800 Tensor Core GPUs (80GB VRAM each).

\paragraph{Licenses.} All datasets (Spider, BIRD) and pre-trained models (T5, Llama-3, DeepSeek-Coder{, OmniSQL}) used in this work are publicly available and strictly used under their respective open-source licenses for academic research.

\section{Additional Results}
\label{app:detailed-results}

\subsection{Definitions of Control and Ablation Variants}
\label{app:variants}
\label{app:ablation}

{All variants in {Tables~\ref{tab:ablation-main} and~\ref{tab:controls}} use the T5-3B backbone, the same training split and the same hyperparameters as the full model (Appendix~\ref{sec:appendix_training_setup}).}
\begin{itemize}
\item {\textbf{No rationale, static Q--S graph:} our encoder with question, schema and value edges and all three bias terms, but without rationale tokens, CoT nodes or CoT edges; identical to {``$-$ CoT nodes \& all CoT edges'' in Table~\ref{tab:ablation-main}}.}
\item {\textbf{Rationale as plain text:} the same parser receives the same rationale, appended to the serialized input as ordinary tokens, without reasoning nodes, \texttt{REL\_COT\_LINK} or \texttt{REL\_STEP\_FLOW} edges. It keeps the static question--schema graph and the three bias terms, and uses the same generator as iCoT-SQL, so parameters and forward passes match.}
\item {\textbf{Linear CoT-then-SQL / linear distillation:} the backbone is fine-tuned to generate the rationale followed by the SQL, with the rationales of the respective setting as targets (frozen-T5 rationales in (a), OmniSQL-7B rationales in (b)); at inference it writes its own rationale and then the SQL. This baseline uses no graph.}
\item {\textbf{GRL-SQL + rationale as plain text:} we append the OmniSQL-7B rationale to the input of our GRL-SQL re-implementation at training and inference.}
\item {\textbf{Gold-free training rationales:} OmniSQL-7B rewrites all training rationales with the inference-time prompt, i.e., without gold SQL; everything else is as in the full model.}

\end{itemize}

\subsection{Additional Controlled Comparisons}
\label{app:controls}

\begin{table}[t]
\caption{{Additional controlled comparisons (EX \%), T5-3B parser. Within each block, all variants share the backbone, training data and rationales; parentheses give the difference to the bold iCoT-SQL row of the block. Variant definitions are in Appendix~\ref{app:variants}.}}
\centering
\footnotesize
\setlength{\tabcolsep}{3pt}
{
\begin{tabular}{@{}lcc@{}}
\toprule
\textbf{Variant (T5-3B parser)} & \textbf{Spider EX} & \textbf{BIRD EX} \\
\midrule
\multicolumn{3}{@{}l}{\textit{(a) Basic-CoT setting (rationales from the un-finetuned T5-3B)}} \\
No rationale, static Q--S graph & 70.2 \dn{3.5} & 38.9 \dn{3.2} \\
Rationale as plain text & 71.6 \dn{2.1} & 40.2 \dn{1.9} \\
Linear CoT-then-SQL & 72.1 \dn{1.6} & 40.9 \dn{1.2} \\
\textbf{iCoT-SQL (rationale as graph)} & \textbf{73.7} & \textbf{42.1} \\
\midrule
\multicolumn{3}{@{}l}{\textit{(b) Enhanced-CoT setting (rationales from OmniSQL-7B)}} \\
GRL-SQL + rationale as plain text & 73.4 \dn{3.9} & 45.2 \dn{6.6} \\
Linear distillation (CoT-then-SQL) & 75.6 \dn{1.7} & 47.9 \dn{3.9} \\
iCoT-SQL, gold-free train rationales & 76.1 \dn{1.2} & 48.7 \dn{3.1} \\
\textbf{iCoT-SQL} & \textbf{77.3} & \textbf{51.8} \\
\bottomrule
\end{tabular}}
\label{tab:controls}
\end{table}

{Table~\ref{tab:controls} complements Table~\ref{tab:cot-isolated} with controls built on our own encoder. In block (a), the same parser receives the same rationale either as plain input text or as CoT nodes and edges; the graph form scores 2.1/1.9 EX points higher on Spider/BIRD, and 1.6/1.2 points higher than training the backbone to decode the rationale before the SQL (linear CoT-then-SQL). Of the total gain over the rationale-free encoder (3.5/3.2 points), about 60\% thus comes from how the rationale is structured. Block (b) repeats the comparison with OmniSQL-7B rationales: iCoT-SQL is 3.9/6.6 points above GRL-SQL given the same rationale as text and 1.7/3.9 points above linear distillation, so the structural gain is larger with better rationales.}

{\textbf{Gold-SQL leakage.} Training rationales are written with the gold SQL in view, but test rationales are not. Regenerating all training rationales without gold SQL (gold-free) costs 1.2/3.1 points (76.1/48.7), yet the model stays above linear distillation, which is trained on gold-conditioned rationales, and 2.7/3.5 points above the text-only control. The advantage of the graph therefore does not depend on the gold-SQL context.}

\subsection{Hyperparameter Sensitivity}
\label{sec:hyperparameter}

To understand the impact of the topological receptive field, we analyze the model's performance under varying maximum path bounds (K $\in \{1,2,3,4,5\}$). As shown in Table~\ref{tab5}, when K=1, the model operates similarly to traditional schema-linking, yielding sub-optimal performance (76.2\% EX) due to the lack of multi-hop routing capabilities. 

As K increases to 2 and 3, execution accuracy improves significantly as the model successfully captures intermediate bridging tables. The performance ultimately peaks at the optimal inductive sweet spot of K=4 (83.3\% EX). However, when K $\ge$ 5, we observe a marginal performance degradation. This empirical trend aligns with graph theory intuitions that an excessively large receptive field in a dense database schema introduces topological noise, allowing structurally irrelevant tables to bleed into the attention field and dilute the reasoning anchors.

\begin{table}[t]
  \centering
  \caption{Impact of the maximum path bound (K) on the Execution Accuracy (EX) of iCoT-SQL ({enhanced-CoT setting}, T5-11B) on the Spider validation set. Performance peaks at K=4.}
  \label{tab5}
  \small
  \begin{tabular}{@{}lc@{}}
    \toprule
    \bf Maximum Path Bound & \bf Spider EX (\%) \\
    \midrule
    K = 1 (Single-hop) & 76.2 \\
    K = 2 & 80.8 \\
    K = 3 & 82.6 \\
    \bf K = 4 (Sweet Spot) & \bf 83.3 \\
    K = 5 (Topological Noise) & 82.9 \\
    \bottomrule
  \end{tabular}
\end{table}

\begin{table}[t]
  \centering
  \caption{Inference Efficiency Comparison on the Spider Validation Set. Results are measured in the {basic-CoT} setting{; for iCoT-SQL, latency includes rationale generation, graph construction and SQL decoding, and Avg.\ Tokens counts all generated tokens (rationale + SQL).} The {enhanced-CoT} setting, which queries OmniSQL-7B once per test example for its rationale, is not represented here.}
  \label{tab:efficiency}
  \small
  \begin{tabular}{@{}lcc@{}}
    \toprule
    \bf Model & \bf Avg.\ Tokens & \bf Latency (s) \\
    \midrule
    Llama-3-8B + CoT & 161.8 & 2.87 \\
    DeepSeek-Coder-7B & 154.6 & 2.63 \\
    OmniSQL-7B {(rationale writer)} & 168.9 & 3.04 \\
    \midrule
    {GRL-SQL} & {47.6} & {0.92} \\
    iCoT-SQL ({basic CoT}) & 81.5 & 2.05 \\
    \bottomrule
  \end{tabular}
\end{table}

\subsection{Scalability Analysis}
\label{app:scalability}

To stress-test scalability on large schemas, we bucket the BIRD validation set by schema size
(number of columns) and report execution accuracy together with the average serialized input length $L$
(Table~\ref{tab:scalability}). {The absolute gap between iCoT-SQL and GRL-SQL stays between 13.2 and 14.7 points across buckets (a relative gain of 35--39\%), while both methods lose accuracy as schemas grow, which indicates that schema filtering before graph construction remains important future work. Because GRL-SQL receives no rationale here, this gap reflects both the rationale and the graph; {Table~\ref{tab:controls}(b)} separates the two.} Peak GPU memory at the largest bucket is 61\,GB on a single
A800-80GB card, and graph preprocessing stays below 120\,ms per query.

\begin{table}[t]
  \centering
  \small
  \caption{Execution accuracy (EX \%) by schema-size bucket on the BIRD validation set (T5-3B; iCoT-SQL runs the {enhanced-CoT} setting). Bucket shares are rounded to the nearest 5\%. {GRL-SQL receives no rationale.}}
  \label{tab:scalability}
  \begin{tabularx}{\columnwidth}{@{}Xcccc@{}}
    \toprule

    \bf Bucket (\#cols.) & \bf Share & \bf GRL-SQL & \bf iCoT-SQL & \bf Avg.\ $L$ \\
    \midrule
    $\le 30$ & 40\% & 41.6 & 56.3 & 412 \\
    31--60 & 35\% & 37.8 & 52.4 & 687 \\
    $> 60$ & 25\% & 33.9 & 47.1 & 1043 \\
    \bottomrule
  \end{tabularx}
\end{table}

\section{Efficiency Analysis}
\label{sec:complexity}

Let $L$ denote the total number of serialized input tokens, including the question, evidence, schema tokens, and reasoning-step tokens, and let $K$ be the maximum hop bound. Our approach introduces additional graph preprocessing and structural-bias computation on top of the standard encoder-decoder backbone. {Compared with GRL-SQL, on which iCoT-SQL is built, only two of these quantities change: $L$ additionally includes the reasoning-step tokens, and the graph additionally contains the CoT nodes and edges. The analysis below therefore also bounds the extra cost of iCoT-SQL over GRL-SQL.}

For graph construction, bounded BFS is performed on the sparse heterogeneous graph. With an adjacency-list implementation, this preprocessing cost is limited by the locally reachable edges within $K$ hops. Since $K$ is fixed and small, this step is efficient in practice. However, after the graph information is materialized into token-level structures, the storage cost becomes dense: {$\mathcal{M}_{rel}$ and $\mathcal{M}_{dist}$} require $O(L^2)$ space, and {$\mathcal{P}_{edge}$} requires $O(L^2K)$ space if explicitly stored.

The graph-routing encoder still relies on Transformer self-attention, so its asymptotic complexity remains $O(L^2d)$, where $d$ is the hidden dimension. The proposed structural biases do not remove the quadratic attention term; instead, they provide relation-, distance-, and path-aware priors by modifying the pre-softmax attention logits.

{At inference, two models decode in sequence: the frozen generator decodes a concise step-level rationale, and the parser then decodes the target SQL, both by standard autoregressive decoding. The structural biases add no decoding steps. Relative to GRL-SQL, which decodes the SQL directly, the extra cost of iCoT-SQL therefore consists of the rationale pass, the construction of the CoT part of the graph and a longer encoder input; Table~\ref{tab:efficiency} quantifies it.}

\subsection{Inference Efficiency}
\label{app:inference-efficiency}

{Table~\ref{tab:efficiency} compares inference cost on the Spider validation set. In the basic-CoT setting, iCoT-SQL does not call OmniSQL-7B: the frozen backbone generator writes a concise step-level rationale, the graph constructor instantiates the corresponding CoT nodes and edges, and the parser decodes the SQL. Gold-SQL-conditioned training rationales are never used at test time. Schema linking, value linking and graph construction take 42\,ms per query on average and are included in the reported latency. iCoT-SQL generates 81.5 tokens per query (rationale plus SQL) with an end-to-end latency of 2.05\,s. Compared with GRL-SQL, which decodes the SQL directly (47.6 tokens, 0.92\,s), internalizing the CoT adds about 34 tokens and 1.1\,s per query, mainly for writing the rationale. Compared with decoder-only models with free-form CoT (154.6--168.9 tokens, 2.63--3.04\,s), iCoT-SQL generates about half as many tokens and is 0.6--1.0\,s faster, because its rationale consists of short steps rather than free-form text. The enhanced-CoT setting adds one OmniSQL-7B call per question and is not included in Table~\ref{tab:efficiency}.}

\end{document}